\documentclass[10pt,twocolumn,letterpaper]{article}

\usepackage{wacv}
\usepackage[accsupp]{axessibility} % Improves PDF readability for those with disabilities.

\usepackage[T1]{fontenc}
\usepackage[utf8]{inputenc}
\usepackage{microtype}
\usepackage{inconsolata}
\usepackage{multirow,array,tabularx,threeparttable}
\usepackage{adjustbox}
\usepackage{algorithm}
\usepackage{algpseudocode}
\usepackage{float}
\usepackage{placeins}
\usepackage[most]{tcolorbox}
\usepackage{arydshln}
\usepackage{makecell}
\usepackage{colortbl}
\usepackage{tikz}
\usepackage{pgfplots}

\pgfplotsset{compat=1.18}

\makeatletter
\def\input@path{{./}}
\makeatother
\graphicspath{{./}}

\newcommand{\method}{NeuroVQA\xspace}

\definecolor{boxblue}{HTML}{EEF5FF}
\definecolor{boxgreen}{HTML}{EFFAF0}
\definecolor{boxpink}{HTML}{FFF0F6}
\definecolor{prooftextgreen}{HTML}{0C7D7D}
\definecolor{proofvisualblue}{HTML}{3F83F7}

\newtcolorbox{draftbox}[1][]{
  enhanced,breakable,colback=boxblue,colframe=blue!30!black,
  boxrule=0.5pt,arc=2mm,left=6pt,right=6pt,top=6pt,bottom=6pt,#1}
\newtcolorbox{promptbox}[1][]{
  enhanced,breakable,colback=boxgreen,colframe=green!30!black,
  boxrule=0.5pt,arc=2mm,left=6pt,right=6pt,top=6pt,bottom=6pt,
  fontupper=\ttfamily\small,#1}

\definecolor{wacvblue}{rgb}{0.21,0.49,0.74}
\usepackage[pagebackref,breaklinks,colorlinks,allcolors=wacvblue]{hyperref}

\def\wacvPaperID{1803}
\def\confName{WACV}
\def\confYear{2027}

\title{NeuroVQA: Brain-Inspired Multimodal Proof Magnification for
Knowledge-Based Visual Question Answering}

\author{
Qirui Wang\textsuperscript{1,}\thanks{Equal contribution.}\hspace{0.7em}
Yiding Sun\textsuperscript{1,*}\hspace{0.7em}
Dongxu Zhang\textsuperscript{1,*}\hspace{0.7em}
Fan Song\textsuperscript{2}\hspace{0.7em}
Zhiyuan Tao\textsuperscript{3}\hspace{0.7em}
Shanmin Pang\textsuperscript{1,}\thanks{Corresponding author.}\\[5pt]
\textsuperscript{1}School of Software Engineering, Xi'an Jiaotong University\\[2pt]
\textsuperscript{2}Zhejiang University\quad
\textsuperscript{3}College of William \& Mary
}

\begin{document}
\maketitle

\begin{abstract}
Knowledge-based visual question answering (KB-VQA) requires MLLMs to combine
fine-grained visual evidence with external knowledge. As their parametric
knowledge grows, the bottleneck increasingly shifts from retrieving more
evidence to using the answer-bearing proof already available. Our empirical finding shows that
attention in frozen MLLMs localizes textual and visual proof at systematically
different decoder depths: textual signals peak in middle-to-late layers,
whereas visual signals peak later. Inspired by cortical magnification, we propose \method, a
training-free inference method that uses attention from validated
modality-specific layers to tag important sentences and adaptively zoom
query-relevant image regions while preserving the full textual context and
visual field. Experiments on Encyclopedic-VQA and InfoSeek with Qwen3-VL and
InternVL-3.5 backbones show that \method achieves consistent gains over strong
retrieval-augmented baselines.
\end{abstract}

\section{Introduction}

\begin{figure}[t]
    \centering
    \includegraphics[width=\columnwidth]{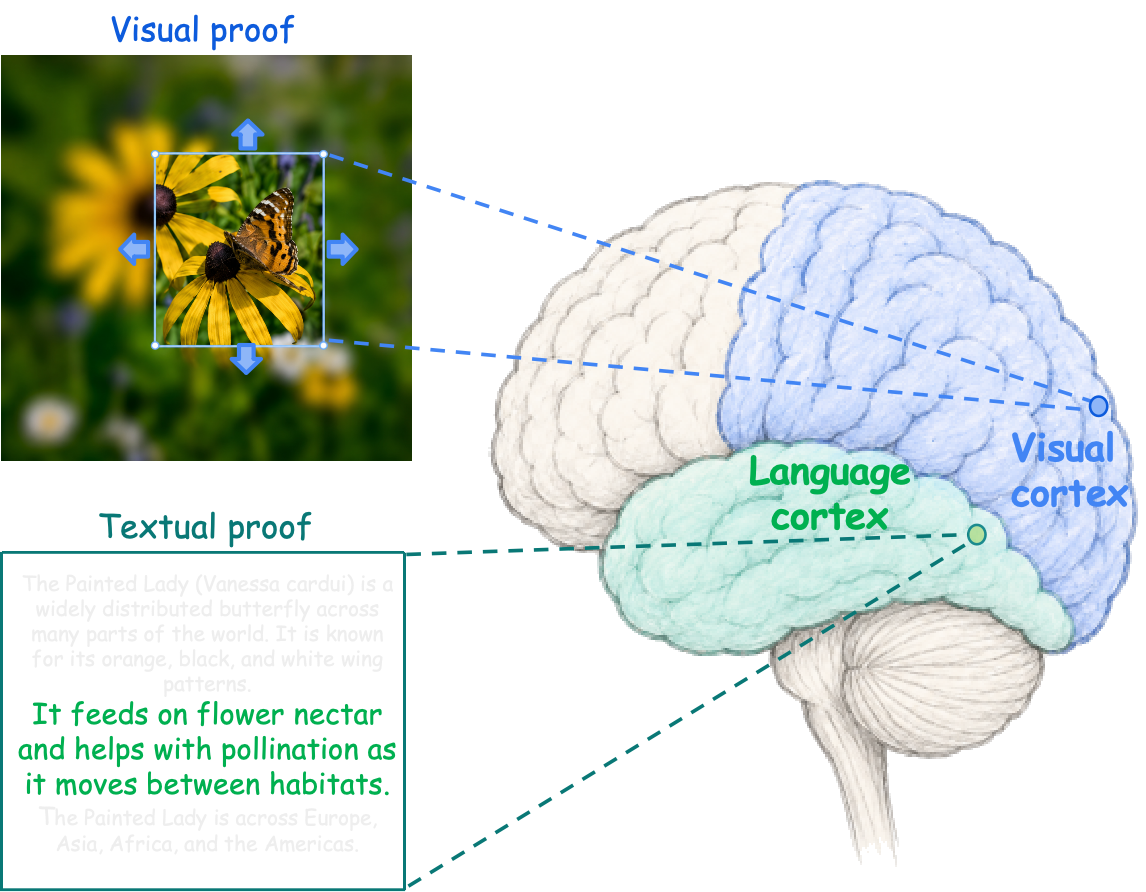}
    \caption{\textbf{From cortical magnification to multimodal proof magnification.} Inspired by human perception, we adaptively expose proof by allocating finer-grained representation to task-relevant image regions and semantically important sentences.}
    \label{fig:motivation}
\end{figure}

Knowledge-based visual question answering (KB-VQA) requires recognizing fine-grained visual entities, retrieving encyclopedic evidence, and selecting the answer-supporting fact \citep{infoseek,mensink2023encyclopedic}.
Having access to relevant evidence, however, does not ensure that a model can
use it. An answer may depend on a small visual region and a few critical
sentences buried in a long retrieved passage. Even when the necessary proof is
present, these details can remain difficult to resolve or prioritize.
This motivates \emph{proof magnification}: making answer-supporting textual and
visual evidence more accessible to the model while retaining its surrounding
context.

We are inspired by \emph{cortical magnification} in human perception, as shown
in Figure~\ref{fig:motivation}. Biological perception allocates
disproportionately large cortical representation to behaviorally important
locations \citep{benson2021cortical}. Applied to KB-VQA, this analogy suggests
allocating finer-grained representation to answer-bearing proof.
Doing so requires a signal that identifies which content deserves emphasis.
Attention offers a possible internal readout: selected heads can locate
query-relevant textual content \citep{wu2025retrieval,zhang2025query}.
We therefore ask whether a frozen MLLM contains usable attention signals for
locating answer-bearing proof across both textual and visual modalities, and
how these signals can guide its magnification.

We first conduct an empirical layer-wise proof-localization study in KB-VQA.
Using a small external proof set with textual proof sentences and visual proof
boxes, we measure whether attention can identify the answer-supporting proof in
each modality. The analysis shows a consistent relative depth shift across
backbones: textual proof is best localized in middle to late
layers, while visual proof becomes more reliable at later layers. This suggests
that proof localization should use separate layer sets for text and
vision rather than uniformly over all layers.

Motivated by the above observations, we propose \method, a training-free inference method
for better proof magnification in frozen MLLMs. Localization is only the
diagnostic step: it identifies where likely proof resides but does not change
what the model can resolve or prioritize. \method shifts from localization to
magnification by using these signals to reallocate representation toward
likely proof while preserving the full retrieved context and visual field.
This shift realizes multimodal knowledge-based evidence magnification across
the textual and visual evidence streams. Specifically, \method first reads attention
from the final prompt token using the validated textual and visual layer sets. It then
aggregates textual attention into sentence scores and inserts proof tags around
selected retrieved sentences; in parallel, it normalizes visual attention into a
patch-level evidence map and projects its row and column marginals into a
bounded resampling grid for visual zoom. The frozen MLLM then generates the
answer from the proof-tagged context and zoomed image.

Our contributions are summarized as follows:
\begin{itemize}
    \item We uncover a consistent modality-specific depth shift in how frozen MLLMs localize multimodal proof. This finding motivates separate text and vision layer readouts.
    \item We introduce \method, the first KB-VQA framework, to the best of our knowledge, that shifts multimodal proof localization into multimodal knowledge-based evidence magnification for frozen MLLMs.
    \item Extensive experiments on various datasets with Qwen3-VL and InternVL3.5 backbones show consistent gains over training-based retrieval-augmented baselines.
\end{itemize}

\section{Related Work}

\paragraph{Knowledge-based VQA.}
Encyclopedic-VQA, InfoSeek, and OVEN require factual or entity-level visual
understanding \citep{mensink2023encyclopedic,infoseek,oven}.
Evidence use is supported by retrieval and prompting
\citep{karpukhin2020dense,dprvqa,wikillava,echosight,yang2025omgm,yu2025prophet},
knowledge augmentation and organization
\citep{deng2025muka,notemr,mmkbrag,tian2025core}, and context-augmented training
\citep{su2025sk}.
These methods improve which evidence reaches the model and how it is combined
with learned knowledge. Once relevant evidence is available, answer generation
still requires identifying the few details that support the question.

\paragraph{Attention-guided evidence.}
Attention provides textual retrieval signals \citep{wu2025retrieval,zhang2025query}
and guides sentence selection or content magnification
\citep{zeng2026attn,zeng2026magnifying}.
Visual evidence can also be localized through saliency
\citep{selvaraju2017grad,wang2020score}, crops, masks, or global-local attention
\citep{zhangmllms,liu2025unveiling,an2025mitigating}.
The distinction between locating evidence and making it usable is central to
our approach: a localized detail may remain visually unresolved or receive
little emphasis within the full context. We use modality-specific attention
to guide explicit proof exposure. Separate readouts account for the possibility
that textual and visual proof become accessible at different decoder depths,
which a single shared attention readout can obscure.

\paragraph{Representation and knowledge organization.}
Complementary directions include semantic alignment and aggregation
\citep{xiao2025rebalancing,sun2025hyperpoint,yang2026knowledge}, temporal modeling
\citep{song2025video}, and explicit knowledge organization
\citep{song2023efficient,huang2026cfms,wu2026intern}.
These directions address how useful information is represented and organized,
providing a broader context for evidence-centered reasoning.

\paragraph{Efficient model reuse.}
Efficiency is pursued through adaptation \citep{sun2026align,sun2026tri},
reward-guided fine-tuning \citep{wang2026pointrft}, quantization
\citep{wang2026personalq}, sparse activation \citep{sun2026spikingmot}, and
selective or compressed reasoning \citep{zhang2026not,zhang2026chain,dong2026better}.
Such strategies act on model parameters, activation patterns, or reasoning
traces.
\method improves input-level proof exposure through sentence tagging and visual
zoom, preserving the full context and visual field without parameter updates.

\section{Layer-wise Proof Signals}
\label{sec:latent_proof_setup}

\begin{figure*}[t]
    \centering
    \includegraphics[width=0.98\textwidth]{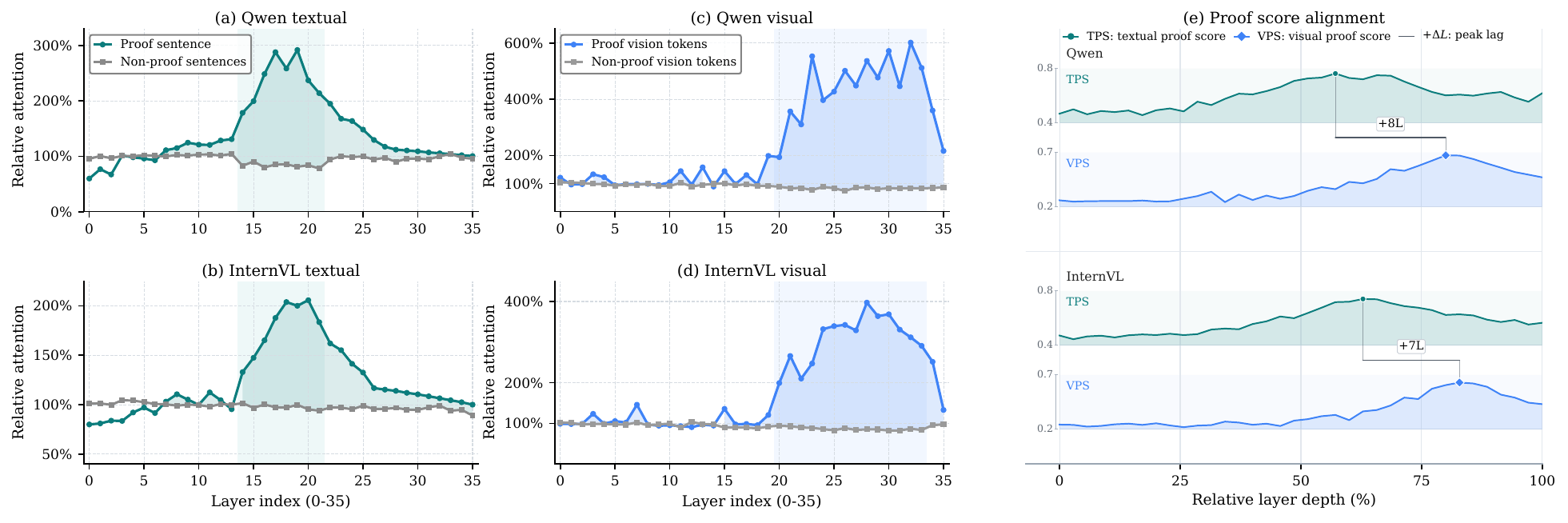}
    \caption{\textbf{Motivation for modality-specific proof localization.}
    Panels (a) and (b) compare layer-wise relative attention to the
    \textcolor{prooftextgreen}{textual} proof sentence against non-proof
    sentences, showing the strongest textual contrast in \textit{mid-to-late layers}.
    Panels (c) and (d) compare attention to \textcolor{proofvisualblue}{visual}
    proof tokens against non-proof visual tokens, with the visual contrast
    concentrated in \textit{later layers}. Panel (e) defines
    \textcolor{prooftextgreen}{TPS} and \textcolor{proofvisualblue}{VPS} as
    textual and visual localization scores. Appendix
    Figure~1 shows the
    consistent layerwise finding across model
    families and scales.
   }
    \label{fig:combined_textual_visual_relative_attention}
\end{figure*}

\paragraph{Setup.}
For each example $x_i=(I_i,q_i,C_i)$, $I_i$ is the image, $q_i$ is the
question, and $C_i=\{s_{i,1},\ldots,s_{i,M}\}$ is the retrieved context
segmented into sentences. We build the original MLLM input and write its final
input token as $z_i$.

For layer selection, we construct an external proof set
\(\mathcal{D}_{\mathrm{diag}}\) of 100 QA samples from the ViQuAE dataset
\citep{lerner2022viquae}. This set is not drawn from the downstream E-VQA or
InfoSeek benchmarks: it is neither a validation/test subset nor the
corresponding training split of those benchmarks. Each sample
contains a verified textual proof sentence
$s_i^\star\in C_i$ and a verified visual proof box $B_i^\star$. The sentence is
manually selected, and the box is initialized from SAM masks
\citep{kirillov2023segment} and manually adjusted when needed. We use
\(\mathcal{D}_{\mathrm{diag}}\) only for layer-wise alignment and layer
selection, never for model training or final evaluation.
Appendix~A gives the construction and quality-control details.
Appendix~A.1 tests proof-set scale and annotator
stability in
Tables~1 and~2.

From the unmodified MLLM input, we read attention from the final input token
$z_i$ to all preceding input tokens. For each decoder layer $\ell$ and head $h$, we
obtain $A_{\ell,h}[z_i,\cdot]$ and restrict its key positions to
retrieved-context tokens and visual patch tokens. For the textual branch, we
average the original restricted values across heads to obtain
$\mathrm{Attn}_{i,\ell}^{T}$, aggregate them into length-normalized sentence
scores, and compare sentences relative to the maximum score. For the visual
branch, we first renormalize each head's restricted values over visual patches
and then average across heads to obtain $\mathrm{Attn}_{i,\ell}^{V}$, a spatial
probability map whose mass determines the allocation of the fixed visual input
budget.
Throughout the paper, hatted variables denote quantities predicted by the
attention-based localizer or generated by the model, starred variables denote
annotated reference proof, and
tildes denote intermediate attention-derived quantities before the final
scoring or projection step.

\paragraph{Attention as a validated signal.}
We use final-input-token attention as an operational localization signal, not as an
explanation of the model's decision. We first validate this
signal on $\mathcal{D}_{\mathrm{diag}}$ by measuring alignment with reference
proof sentences and visual proof boxes. The textual and visual layer
sets are fixed only after this validation step.

\paragraph{Textual proof score.}
Since textual proof is represented at the sentence level, we aggregate token attention into sentence attention and allow each layer to propose exactly one sentence:
\begin{equation}
\hat{s}_i^\ell
=
\arg\max_{s \in C_i}
\frac{1}{|s|}
\sum_{t \in s}
\mathrm{Attn}_{i,\ell}^{T}(t).
\end{equation}
We define the textual proof score as the top-1 sentence hit rate:
\begin{equation}
\mathrm{TPS}_i^\ell = \mathbf{1}[\hat{s}_i^\ell = s_i^\star], \qquad \mathrm{TPS}^\ell = \frac{1}{N}\sum_{i=1}^{N}\mathrm{TPS}_i^\ell .
\end{equation}
Here \(\mathbf{1}[\cdot]\) is the indicator function, and \(s_i^\star\)
denotes the annotated gold proof sentence for example \(i\).
When the gold proof span is mapped to a sentence id, this gives an exact proof
match.

\paragraph{Visual proof score.}

For visual proof, each layer proposes the highest-attended visual patch. Let
$\mathcal{P}_i$ be the visual patch set for image $I_i$, and let
$c(p)=(x_p,y_p)$ be the image-space patch center. The layer-wise visual
prediction is:
\begin{equation}
\begin{aligned}
\hat{p}_i^\ell
&=
\arg\max_{p\in\mathcal{P}_i}
\mathrm{Attn}_{i,\ell}^{V}(p),\\
\hat{z}_i^\ell
&=
c(\hat{p}_i^\ell).
\end{aligned}
\end{equation}
Equivalently, after resizing the patch-level map to the original image domain
$\Omega_i$, write the resized visual attention map as
\(\widetilde{A}_{i,\ell}^{V}\). The corresponding image-domain proof
prediction is:
\begin{equation}
\hat{z}_i^\ell
=
\arg\max_{z\in\Omega_i}
\widetilde{A}_{i,\ell}^{V}(z).
\end{equation}
The visual proof score is the top-1 hit rate inside the reference box:
\begin{equation}
\mathrm{VPS}_i^\ell = \mathbf{1}[\hat{z}_i^\ell \in B_i^\star], \qquad \mathrm{VPS}^\ell = \frac{1}{N}\sum_{i=1}^{N}\mathrm{VPS}_i^\ell .
\end{equation}
If $B_i^\star=(x_i^{\min},y_i^{\min},x_i^{\max},y_i^{\max})$ and
$\hat{z}_i^\ell=(\hat{x}_i^\ell,\hat{y}_i^\ell)$, the hit test checks whether
$x_i^{\min}\leq\hat{x}_i^\ell\leq x_i^{\max}$ and
$y_i^{\min}\leq\hat{y}_i^\ell\leq y_i^{\max}$. Because each layer proposes
only one point, the metric cannot be satisfied by selecting the entire image.

Figure~\ref{fig:combined_textual_visual_relative_attention} summarizes the
motivation in two steps. (a)--(d) first ask whether attention scores
separate proof from non-proof content. Textual proof sentences become most
distinguishable in mid-to-late layers, whereas proof visual tokens become most
distinguishable in the later part of the model. (e) then asks the stricter
localization question: if each layer must directly select its top-attended
sentence or visual point, where do the resulting TPS and VPS peak? The direct
localization scores preserve the same relative shift, with visual proof peaking
later than textual proof, although the absolute peak layer depends on the
backbone. This motivates separate validated layer sets
$\mathcal{L}_{\mathrm{txt}}$ and $\mathcal{L}_{\mathrm{vis}}$. For each
backbone, the layer sets used in the main experiments are selected once on the
100-example external proof set and then reused unchanged downstream.

At inference time, \method uses the validated layer-wise attention signals to localize likely textual and visual
proof, then converts these signals into sentence tagging and visual zoom.

% !TEX root = ../main.tex

\section{Method}
\label{sec:method}

\begin{figure*}[t]
    \centering
    \includegraphics[width=0.98\textwidth]{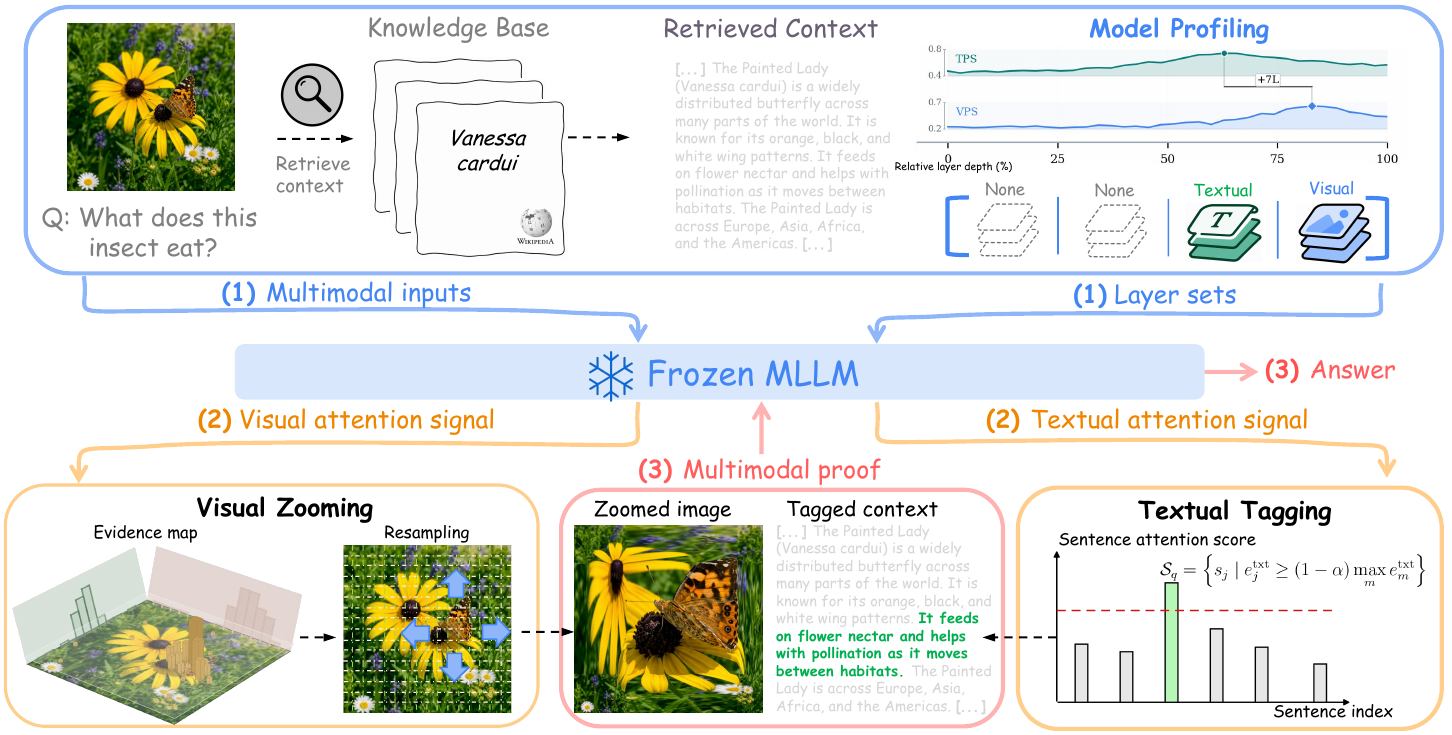}
    \caption{\textbf{Overview of \method.} (1) Given an image, question, retrieved
    context, and modality-specific layer sets selected by model profiling (detailed in Section \ref{sec:latent_proof_setup}). (2) Final-input-token attention is
    converted into two proof signals: visual attention builds an evidence map
    and resampling grid for visual zooming, while textual attention scores
    sentences and tags likely proof. (3) The frozen MLLM generates the answer
    from the tagged context and zoomed image for final answer generation.}
    \label{fig:method_overview}
\end{figure*}

\method is an inference-time procedure that reallocates a frozen MLLM's input
budget toward likely proof. Given an image \(I\), a question \(q\), and retrieved
context \(C=\{s_j\}_{j=1}^{N}\), we run a diagnostic forward pass on the original
MLLM input and read the attention from the final input token \(z_q\) to
preceding text and visual tokens. This attention signal is used only for proof
localization; final answer generation uses a proof-tagged context and a zoomed
image.
The textual and visual layer sets
\((\mathcal{L}_{\mathrm{txt}}, \mathcal{L}_{\mathrm{vis}})\) are selected once
on \(\mathcal{D}_{\mathrm{diag}}\), described in
Section~\ref{sec:latent_proof_setup}; it is separate from the E-VQA and
InfoSeek train, validation, and test splits.
Algorithm~1 in Appendix~D
summarizes the complete inference procedure and specifies the white-box
attention extraction and black-box-compatible answer pass.

\subsection{Stage I: Proof-Guided Textual Tagging}
\label{sec:text_tagging}

Inspired by attention-guided sentence selection \citep{zeng2026attn}, the
textual stage turns token-level attention into sentence-level proof scores.
Let \(\mathcal{T}_j\) be the token indices of retrieved sentence \(s_j\), and let
\(K\) be the number of attention heads. We score each sentence by averaging the
final-input-token attention assigned to its tokens:
\begin{equation}
e_j^{\mathrm{txt}} =
\frac{1}{|\mathcal{L}_{\mathrm{txt}}|K|\mathcal{T}_j|}
\sum_{\ell\in \mathcal{L}_{\mathrm{txt}}}
\sum_{h=1}^{K}
\sum_{t\in\mathcal{T}_j}
A_{\ell,h}[z_q,t].
\label{eq:text_score}
\end{equation}
Here \(|\cdot|\) denotes cardinality. We use the original attention row
\(A_{\ell,h}\) without renormalizing it over retrieved-context tokens. The
denominator averages over the selected textual layers and heads, while
division by \(|\mathcal{T}_j|\) avoids a length bias toward longer sentences.
These sentence scores need not sum to one because selection depends only on
their value relative to the maximum in Eq.~\eqref{eq:text_select}.

The control parameter allows \(0\le\alpha\le1\). For interior values
\(0<\alpha<1\), we retain sentences whose scores are close to the best sentence:
\begin{equation}
\mathcal{S}_q =
\left\{s_j \mid e_j^{\mathrm{txt}}
\ge (1-\alpha)\max_m e_m^{\mathrm{txt}}\right\}.
\label{eq:text_select}
\end{equation}
The main experiments use \(\alpha=0.2\), selected by hyperparameter search on
\(\mathcal{D}_{\mathrm{diag}}\) and then fixed for test-set evaluation. The
ablation also includes two special-case boundary settings that override
Eq.~\eqref{eq:text_select}: \(\alpha=0\) sets
\(\mathcal{S}_q=\emptyset\) and inserts no proof tags, while \(\alpha=1\) sets
\(\mathcal{S}_q=\{s_j\}_{j=1}^{N}\) and tags all sentences.

For each input instance, deterministic post-processing constructs the
proof-tagged context \(C_q^{\mathrm{tag}}\). Each selected sentence is located
verbatim in the original context and enclosed with the tags
\texttt{<PROOF\_START\_HERE>} and \texttt{<PROOF\_END\_HERE>}. The model is
instructed that text between these tags provides potentially useful supporting
proof for answering the question, while the tags themselves are control tokens
and should not be copied into the final response. The final model therefore
receives the original retrieved context with likely proof explicitly tagged,
without rewriting or removing retrieved content during inference.
Appendix~B gives the deterministic tag construction
and exact system and user prompt templates.

\subsection{Stage II: Visual Zoom}
\label{sec:visual-zoom}

Inspired by attention-guided magnification \citep{zeng2026magnifying}, the
visual stage reallocates the fixed image budget toward query-relevant proof. It differs from cropping or masking: the entire image remains visible to
the frozen vision encoder, but rows and columns with stronger visual evidence
receive more output pixels. Appendix~E gives the
visual-token indexing, backbone grids, bounded projection solver, inverse
sampling grid, and rendering rule.

\paragraph{Visual evidence map.}
Given the original MLLM input, let $z_q$ be the final input token before answer
generation, and let $\mathcal{V}$ be the set of visual tokens arranged on a
$P_h\times P_w$ grid. For a visual token $t(r,c)$ at row $r$ and column $c$, we
let $\bar A_{\ell,h}$ denote the raw attention row $A_{\ell,h}$ renormalized
over $\mathcal{V}$; unbarred $A_{\ell,h}$ denotes the original attention row.
The normalized visual evidence map is
\begin{equation}
\pi_q(r,c)=
\frac{\sum_{\ell,h}\bar A_{\ell,h}[z_q,t(r,c)]}
{\sum_{r',c',\ell,h}\bar A_{\ell,h}[z_q,t(r',c')]}.
\label{eq:visual-evidence}
\end{equation}
Here \(\ell\) ranges over \(\mathcal{L}_{\mathrm{vis}}\), \(h\) over all
attention heads, and \(r',c'\) over the patch grid. Unlike the textual
sentence scores, \(\pi_q\) is normalized to sum to one because its row and
column marginals allocate a fixed visual input budget in the next step.
For each backbone, the visual layer set is selected once from the
proof-localization analysis and is fixed thereafter.

\paragraph{Evidence-proportional budgets.}
We reduce \(\pi_q\) to column and row marginals
$a_x(c)=\sum_{r=1}^{P_h}\pi_q(r,c)$ and
$a_y(r)=\sum_{c=1}^{P_w}\pi_q(r,c)$. With $P_x=P_w$ and $P_y=P_h$, the raw
mean-one magnification factors follow one rule:
\begin{equation}
\widetilde g_d(i)=1+\lambda\big(P_d a_d(i)-1\big),\quad d\in\{x,y\}.
\label{eq:raw-visual-budget}
\end{equation}
Here $i$ indexes columns for $d=x$ and rows for $d=y$.
The scalar $\lambda\in[0,1]$ controls how strongly attention can move the image
away from a uniform grid. When $\lambda=0$, all rows and columns keep the same
pixel budget; larger values expand rows or columns whose marginal evidence is
above the grid's uniform allocation level.

\paragraph{Bounded and order-free visual zooming.}
Raw attention-derived factors can cause two issues: noisy peaks may create
extreme local stretching, and sequentially enlarging each grid would make the result
order-dependent. We address both by replacing each raw factor vector with the
closest valid budget vector. For \(d\in\{x,y\}\), we compute
\begin{equation}
g_d=\operatorname{Proj}_{\rho}(\widetilde g_d),\quad d\in\{x,y\}.
\label{eq:bounded-visual-budget}
\end{equation}
Here \(\operatorname{Proj}_{\rho}\) returns the closest vector whose average
entry is one and whose entries lie in \([1/\rho,\rho]\). This keeps the
attention-derived budgets as much as possible while preserving the total pixel
budget and preventing any row or column from being over-stretched. The final pixel budgets are
$p_x(c)=g_x(c)/P_w$ and $p_y(r)=g_y(r)/P_h$, so patch $(r,c)$ receives
approximate area magnification $g_y(r)g_x(c)$. These budgets define a single
monotone sampling grid via prefix sums (Appendix~E):
larger rows or columns receive more pixels by globally reallocating space from
the others, not by overwriting cells. The grid is rendered once at the original
resolution with bilinear interpolation. When $\rho=1$, the constraints allow
only the all-one vector, so the projection also yields the identity grid for any
$\lambda$. Thus either $\lambda=0$ or $\rho=1$ removes visual zoom. Stage II
therefore tunes only $\lambda$ and $\rho$; the layer set, projection rule,
interpolation rule, and output resolution are fixed in advance.

\subsection{Answer Generation}

After text tagging and visual zooming, we query the frozen backbone MLLM with
three inputs: the zoomed image \(I_q^{\mathrm{zoom}}\), the question \(q\), and
the proof-tagged textual context \(C_q^{\mathrm{tag}}\). We view the frozen
MLLM as an answer function
\(M:\mathcal{I}\times\mathcal{Q}\times\mathcal{C}\rightarrow\mathcal{A}\),
which maps an image, a question, and textual context to an answer. It predicts
\begin{equation}
\hat{a} = M(I_q^{\mathrm{zoom}}, q, C_q^{\mathrm{tag}}).
\end{equation}

% !TEX root = ../main.tex
\section{Experiments}
\label{sec:exp}

\subsection{Experimental Settings}

\paragraph{Datasets and metrics.}
We evaluate on two knowledge-based visual question answering benchmarks.
Following prior work, we use the official benchmark-specific evaluation
protocols to compute the scores. For Encyclopedic-VQA, we evaluate on
the official test split, including the Single-Hop and All subsets \citep{mensink2023encyclopedic}.
For InfoSeek, we use the common validation setting and evaluate on the full
validation split, including Unseen-Question, Unseen-Entity, and All subsets
\citep{infoseek}. Appendix~G gives the dataset statistics,
evaluated splits, and benchmark-specific answer scoring rules.
All layer sets and hyperparameters used for the main benchmark results are
selected on the 100-example \(\mathcal{D}_{\mathrm{diag}}\) from
Section~\ref{sec:latent_proof_setup}.
\(\mathcal{D}_{\mathrm{diag}}\) is not constructed from E-VQA or InfoSeek and
therefore is disjoint from all final evaluation examples.

\paragraph{Backbones and retrieval.}
We evaluate InternVL3.5-8B and Qwen3-VL-8B \citep{wang2025internvl3,bai2025qwen3}. For all baseline rows and for \method, retrieval uses EVA-CLIP-8B over the benchmark-specific Wikipedia knowledge base: approximately 2M pages for Encyclopedic-VQA and approximately 100K pages for InfoSeek. Each Wikipedia entity is represented by a short textual summary embedded with the EVA-CLIP text encoder \citep{evaclip}. The EVA-CLIP visual encoder embeds the input image, and FAISS ranks the entity-summary embeddings by inner-product similarity \citep{faiss}. The top-\(K_{\mathrm{ret}}\) retrieved entity summaries are concatenated as textual context before \method applies proof selection. We treat each retrieved summary as one passage; the main setting uses \(K_{\mathrm{ret}}=5\).

\paragraph{Baselines.}
We compare \method with four retrieval-augmented KB-VQA and multimodal RAG
baselines: Wiki-LLaVA \citep{wikillava}, EchoSight \citep{echosight}, NoteMR
\citep{notemr}, and MMKB-RAG \citep{mmkbrag}. All baselines use the same
backbone, benchmark-specific Wikipedia knowledge base, and EVA-CLIP-8B
top-$5$ retrieval pool as \method. Appendix~H
specifies how each baseline uses these inputs.

% !TEX root = ../main.tex
\begin{table}[t]
\definecolor{steelbluev2}{HTML}{DAE8FC}
\definecolor{steelblue}{HTML}{82B0D2}
\definecolor{color3}{HTML}{FEFAE0}
\definecolor{OurColor}{HTML}{FEFAE0}

\centering
\scriptsize
\setlength{\tabcolsep}{1.4pt}
\begin{tabular}{@{}lcccccc@{}}
\toprule
\multirow{2}{*}{\textbf{Method}}
& \multicolumn{2}{c}{\textbf{E-VQA}}
& \multicolumn{3}{c}{\textbf{InfoSeek}}
& \multirow{2}{*}{\textbf{Avg}} \\
\cmidrule(lr){2-3}
\cmidrule(lr){4-6}
& Single-Hop$\uparrow$
& All$\uparrow$
& Unseen-Q$\uparrow$
& Unseen-E$\uparrow$
& All$\uparrow$
& \\
\midrule
\midrule

\multicolumn{7}{c}{InternVL3.5-8B} \\
\midrule

Base MLLM
& 16.7 & 16.9
& 14.5 & 12.9 & 13.7
& 15.3 \\

\hdashline

Wiki-LLaVA
& 29.4 & 28.2
& 35.5 & 34.7 & 35.1
& 31.7 \\

EchoSight
& 33.6 & 32.1
& 34.8 & 34.5 & 34.6
& 33.4 \\

NoteMR
& 31.8 & 30.5
& 36.9 & 37.2 & 37.0
& 33.8 \\

MMKB-RAG
& 39.0 & 36.2
& 38.0 & 37.8 & 37.9
& 37.1 \\

\hdashline

\rowcolor[gray]{0.95}
\textbf{\method}
& \textbf{41.5} & \textbf{40.6}
& \textbf{41.8} & \textbf{41.5} & \textbf{41.7}
& \textbf{41.2} \\

\midrule
\midrule

\multicolumn{7}{c}{Qwen3-VL-8B} \\
\midrule

Base MLLM
& 20.1 & 20.3
& 20.8 & 18.5 & 19.2
& 19.8 \\

\hdashline

Wiki-LLaVA
& 31.0 & 29.6
& 36.8 & 36.2 & 36.5
& 33.1 \\

EchoSight
& 34.5 & 33.0
& 35.6 & 35.2 & 35.4
& 34.2 \\

NoteMR
& 33.4 & 31.9
& 38.3 & 38.7 & 38.5
& 35.2 \\

MMKB-RAG
& 40.0 & 37.4
& 39.1 & 38.9 & 39.0
& 38.2 \\

\hdashline

\rowcolor[gray]{0.95}
\textbf{\method}
& \textbf{42.6} & \textbf{41.5}
& \textbf{44.1} & \textbf{44.3} & \textbf{44.2}
& \textbf{42.9} \\

\bottomrule
\end{tabular}%
\caption{Performance comparison on knowledge-based visual question answering
benchmarks. Avg is computed as the mean of E-VQA All and InfoSeek All.}
\label{tab:kbvqa_main}
\end{table}

\begin{table}[t]
\centering
\footnotesize
\setlength{\tabcolsep}{1.5pt}
\renewcommand{\arraystretch}{1.05}
\begin{tabular}{lccc}
\toprule
\multirow{2}{*}{\textbf{Layer set}}
& \multicolumn{2}{c}{\textbf{Proof score}}
& \textbf{E-VQA} \\
\cmidrule(lr){2-3}\cmidrule(lr){4-4}
& TPS & VPS & Acc. \\
\midrule
\hspace{1em} $\mathcal{L}_{0\%\text{--}100\%}$
& 60.3{\scriptsize\textcolor{gray}{ (0.0\%)}}
& 39.3{\scriptsize\textcolor{gray}{ (0.0\%)}}
& 37.1{\scriptsize\textcolor{gray}{ (0.0\%)}} \\
\hdashline
\hspace{1em} Random layers
& 59.6{\scriptsize\textcolor{red}{ (-1.2\%)}}
& 38.8{\scriptsize\textcolor{red}{ (-1.3\%)}}
& 36.8{\scriptsize\textcolor{red}{ (-0.8\%)}} \\
\hspace{1em} $\mathcal{L}_{0\%\text{--}50\%}$
& 54.0{\scriptsize\textcolor{red}{ (-10.4\%)}}
& 27.8{\scriptsize\textcolor{red}{ (-29.3\%)}}
& 35.8{\scriptsize\textcolor{red}{ (-3.5\%)}} \\
\hspace{1em} $\mathcal{L}_{50\%\text{--}100\%}$
& 66.5{\scriptsize\textcolor{prooftextgreen}{ (+10.3\%)}}
& 50.8{\scriptsize\textcolor{prooftextgreen}{ (+29.3\%)}}
& 39.4{\scriptsize\textcolor{prooftextgreen}{ (+6.2\%)}} \\
\hspace{1em} $\mathcal{L}_{50\%\text{--}75\%}$
& 71.8{\scriptsize\textcolor{prooftextgreen}{ (+19.1\%)}}
& 44.3{\scriptsize\textcolor{prooftextgreen}{ (+12.7\%)}}
& 40.0{\scriptsize\textcolor{prooftextgreen}{ (+7.8\%)}} \\
\hspace{1em} $\mathcal{L}_{75\%\text{--}100\%}$
& 66.3{\scriptsize\textcolor{prooftextgreen}{ (+10.0\%)}}
& 57.2{\scriptsize\textcolor{prooftextgreen}{ (+45.5\%)}}
& 40.2{\scriptsize\textcolor{prooftextgreen}{ (+8.4\%)}} \\
\hdashline
\hspace{1em} \method Static$^\dagger$
& 71.8{\scriptsize\textcolor{prooftextgreen}{ (+19.1\%)}}
& 57.2{\scriptsize\textcolor{prooftextgreen}{ (+45.5\%)}}
& 40.9{\scriptsize\textcolor{prooftextgreen}{ (+10.2\%)}} \\
\rowcolor[gray]{0.95}
\hspace{1em} \textbf{\method Profiling}
& \textbf{73.4{\scriptsize\textcolor{prooftextgreen}{ (+21.7\%)}}}
& \textbf{61.6{\scriptsize\textcolor{prooftextgreen}{ (+56.7\%)}}}
& \textbf{41.5{\scriptsize\textcolor{prooftextgreen}{ (+11.9\%)}}} \\
\bottomrule
\end{tabular}
\caption{Evidence-layer selection on Qwen3-VL-8B. TPS and VPS measure top-1
localization of the reference textual proof sentence and visual proof box on
the ViQuAE diagnostic set; Acc. is E-VQA All accuracy obtained with the same
selected layers. Parentheses show relative changes from
the all-layer baseline; gray marks the reference, red a decrease, and green an
increase. The preset ($\dagger$) fixes text to 50\%--75\% and vision to
75\%--100\% of normalized depth. Appendix~
C.1 gives the full results.}
\label{tab:layer-profiling-core}
\end{table}

\subsection{Main Results on KB-VQA}

\paragraph{Results across benchmarks.}
 \method ranks first in every E-VQA and InfoSeek column for both backbones. Relative to
MMKB-RAG, E-VQA All improves by 4.4/4.1 points and InfoSeek All by 3.8/5.2
points for InternVL3.5-8B/Qwen3-VL-8B; Avg rises from 37.1/38.2 to 41.2/42.9.
The larger E-VQA gains on All than Single-Hop suggest greater benefit when the
retrieved context is noisier.
Table~8 shows the same trend on larger
Qwen3-VL-32B and InternVL3.5-14B backbones against NoteMR, a training-free
method.
The Base MLLM and Wiki-LLaVA rows in Table~\ref{tab:kbvqa_main} provide the
zero-shot and direct-RAG controls, respectively.

\begin{figure*}[t]
    \centering
    \begin{minipage}[t]{0.49\textwidth}
        \centering
        \includegraphics[width=\linewidth]{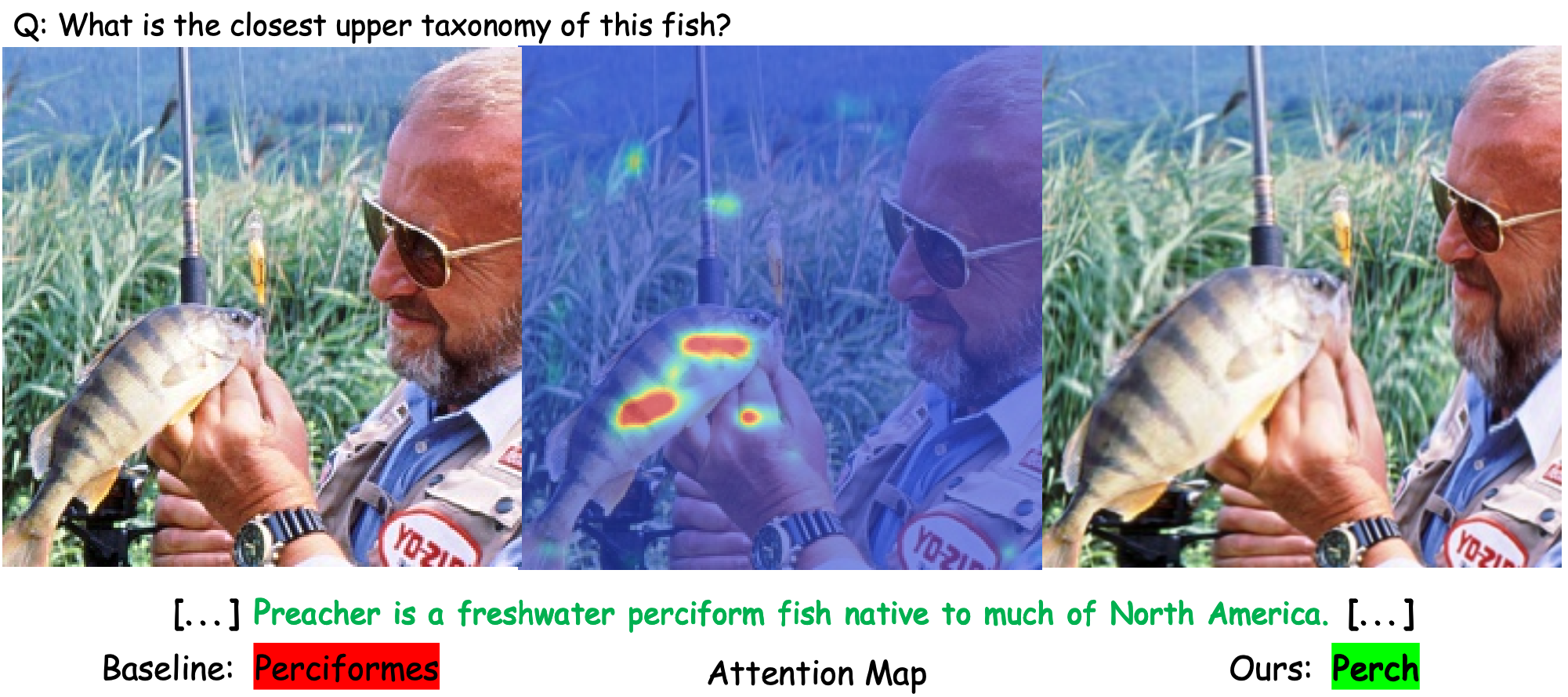}
    \end{minipage}\hfill
    \begin{minipage}[t]{0.49\textwidth}
        \centering
        \includegraphics[width=\linewidth]{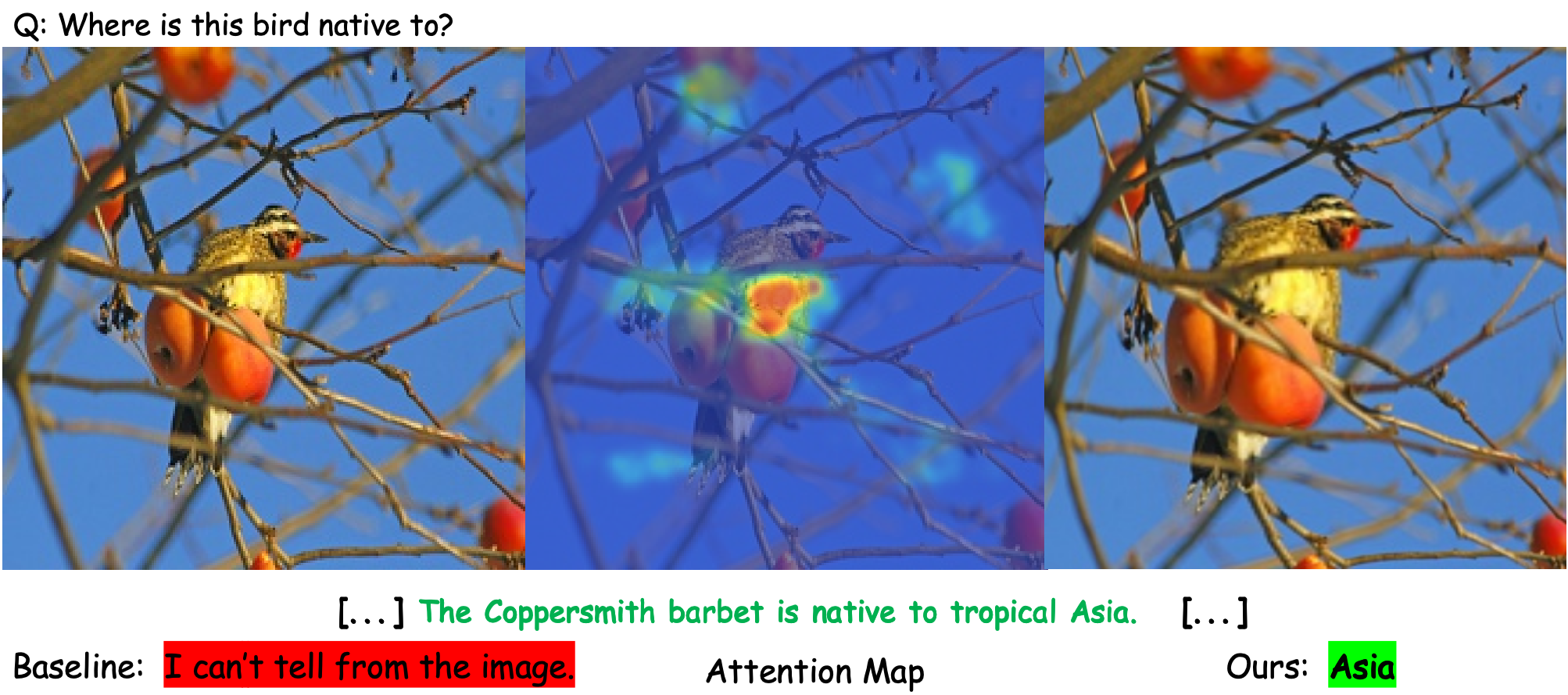}
    \end{minipage}
    \caption{\textbf{Multimodal proof magnification on InfoSeek.}
    Left: \textcolor{proofvisualblue}{Visual zoom} drives adaptive
    magnification toward the fish. This corrects ``Perciformes'' to
    ``Perch.'' Right: \textcolor{prooftextgreen}{Textual tagging}
    exposes the answer-bearing sentence. This corrects an unanswerable
    response to ``Asia.''}
    \label{fig:infoseek_main}
\end{figure*}

Quantitative results in Figure~\ref{fig:infoseek_main} illustrates the two complementary mechanisms on
InfoSeek. In the visual case, attention localizes the fish and drives adaptive
zoom; in the textual case, proof tags expose the sentence that directly states
the bird's native region. Additional E-VQA and InfoSeek examples are provided
in Appendix~I, Figures~6
and~7.

\paragraph{Computational efficiency.}
Although \method uses two sequential passes, on E-VQA it uses
77.6 TFLOPs per sample and 1.31 A100 GPU-hours, 38.7\% and 23.8\% less than
MMKB-RAG (126.5 TFLOPs and 1.72 GPU-hours), while improving All accuracy by
4.1 points. Relative to single-call Wiki-LLaVA, it uses 1.60$\times$ the
compute and 3 GB more peak memory for an 11.9-point gain.
Table~10 in Appendix~J gives the complete
efficiency comparison.

\paragraph{Transferable preset and optional profiling.}
Table~\ref{tab:layer-profiling-core} shows that
reading all decoder layers dilutes both proof signals, while normalized
ranges reveal a modality trade-off: 50\%--75\% gives the strongest textual
signal, whereas 75\%--100\% gives the strongest visual signal. Combining
these ranges yields a deployment-oriented \method preset that requires neither
new target-specific proof annotation nor target-model layer tuning. Relative to
the all-layer aggregation, this preset raises E-VQA All from 37.1\% to 40.9\% and
InfoSeek All from 39.6\% to 43.1\%. Optional model-specific profiling further
raises the scores to 41.5\% and 44.2\%, gains of 0.6 and 1.1 points over the
preset. Thus, the transferable modality-specific depth rule provides the main
practical mechanism, while profiling remains an optional accuracy calibration. Appendices~C and~
C.1 show the complete profiles and
layer-selection results.

\paragraph{Proof-set scale and annotation stability.}
The scaling study draws 100-, 200-, 500-, and 1,000-example
category-stratified subsets from the same annotated ViQuAE proof pool
\citep{lerner2022viquae}; layers selected from the full pool define the overlap
reference. The 100-example subset attains one-layer-tolerant overlap
$J_{\pm1}=0.88/0.84$ for text/vision, while increasing the ViQuAE subset to
1,000 keeps the corresponding E-VQA All accuracy within 41.2--41.5\%.
We also evaluate visual-layer selection independently on 1,000 verified
Visual CoT examples~\citep{shao2024visualcot}. Five
independent annotators yield pairwise
$J_{\pm1}=0.94\pm0.04/0.92\pm0.05$ for text/vision, mean peak shifts below one
layer, and the same 41.5\% mean accuracy. Thus, a 100-example
category-stratified ViQuAE subset identifies stable depth bands without
depending on one annotator. Appendix~A.1, including
Tables~1 and~2, gives
the full results.

\begin{figure}[t]
    \centering
    \includegraphics[width=\columnwidth]{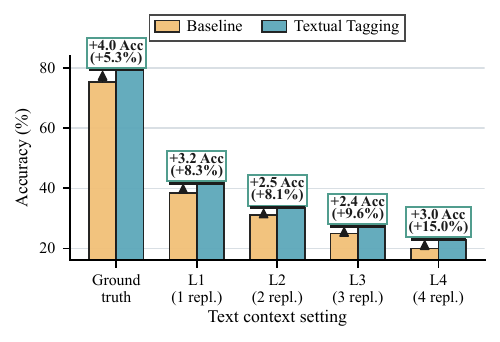}
    \caption{Text-side distractor robustness on Qwen3-VL-8B / E-VQA. Each input
    contains five passages. The ground-truth setting contains only gold-proof passages
    from the knowledge page of the ground-truth entity. For \(L_r\)
    (\(r\in\{1,2,3,4\}\)), we replace \(r\) of those passages with randomly
    sampled passages from other pages in the benchmark knowledge base.}
    \label{fig:text_distractor_density}
\end{figure}

\paragraph{Text-side distractor robustness.}
Figure~\ref{fig:text_distractor_density} shows that tagging remains beneficial
at every noise level, even though absolute accuracy falls as distractors replace
gold evidence. On the all-gold context, tagging gains $+4.0$ points
($75.3\!\to\!79.3\%$); at L1--L4, the gains are $+3.2$, $+2.5$, $+2.4$, and
$+3.0$ points. The persistent margin shows that sentence-level proof allocation
helps the model exploit the relevant evidence that remains. The decline in
absolute accuracy also marks a complementary limit: proof magnification cannot
substitute for evidence that has been removed.

\begin{figure}[t]
    \centering
    \includegraphics[width=\columnwidth]{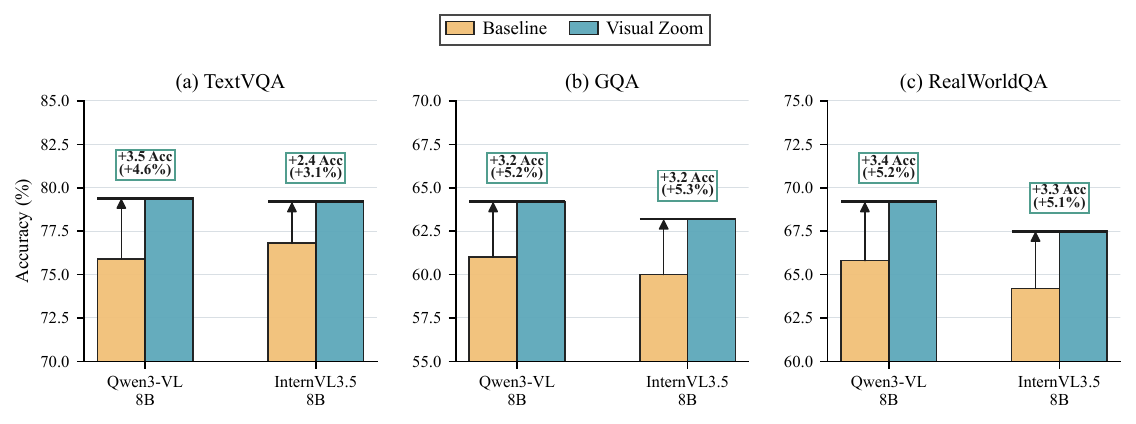}
    \caption{Visual-branch transfer on three vision-only benchmarks. We compare the
    original image-question prompt (Baseline) with the same prompt using
    Stage~II visual zooming (Visual Zoom).}
    \label{fig:mllm_vision_robustness}
\end{figure}

\paragraph{Visual-branch transfer to vision-only benchmarks.}
We evaluate the visual zoom branch of \method in isolation on three non-KB-VQA
benchmarks: TextVQA~\cite{textvqa} (text reading), GQA~\cite{hudson2019gqa}
(compositional reasoning), and RealWorldQA~\cite{realworldqa} (spatial
reasoning). Figure~\ref{fig:mllm_vision_robustness} shows consistent gains for
both backbones (avg.\ $+3.4$ and $+3.0$ points). GQA and RealWorldQA improve by
$+3.2$--$+3.4$ points on both backbones, consistent with visual zoom helping
when answers require localizing relational or spatial evidence. TextVQA also
benefits, particularly for Qwen3-VL-8B ($+3.5$ points), as expected when zooming
small text regions. These results confirm that the visual branch transfers to
vision-only settings without benchmark-specific adaptation or extra training.
Appendix~I further tests corrupted images in
Figure~4.

\begin{figure}[t]
    \centering
    \includegraphics[width=\columnwidth]{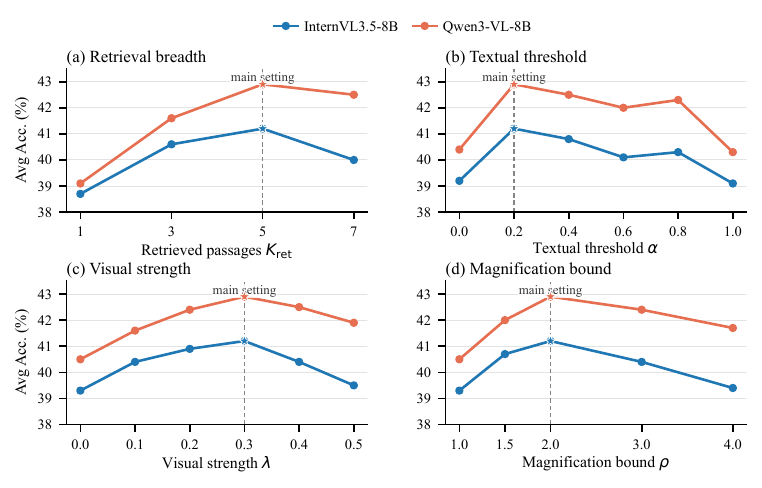}
    \caption{Sensitivity of \method. Each panel shows Avg Acc. computed as in
    Table~\ref{tab:kbvqa_main} while varying one setting and keeping the others
    fixed.}
    \label{fig:visual_zoom_hparams}
\end{figure}

\begin{table}[t]
\centering
\footnotesize
\setlength{\tabcolsep}{1.4pt}
\renewcommand{\arraystretch}{1.0}
\begin{tabular}{@{}lccccc@{}}
\toprule
\multirow{2}{*}{\textbf{Method}} 
& \multicolumn{2}{c}{\textbf{E-VQA}} 
& \multicolumn{3}{c}{\textbf{InfoSeek}} \\
\cmidrule(lr){2-3} 
\cmidrule(lr){4-6}
& \shortstack{Single-\\Hop} & All
& \shortstack{Unseen-\\Q} & \shortstack{Unseen-\\E} & All \\
\midrule

\multicolumn{6}{l}{\textbf{\textit{Qwen3-VL-8B}}} \\
\rowcolor[gray]{0.95} 
\hspace{1em} + \method
& \textbf{42.6} & \textbf{41.5} 
& \textbf{44.1} & \textbf{44.3} & \textbf{44.2} \\
\hspace{1em} w/o Layer Probing
& 38.5 & 37.1
& 40.0 & 39.3 & 39.6 \\
\hspace{1em} w/o Textual Tagging
& 40.6 & 39.0 
& 41.1 & 42.3 & 41.7 \\
\hspace{1em} w/o Visual Zoom 
& 40.1 & 39.6 
& 41.8 & 41.0 & 41.4 \\

\midrule

\multicolumn{6}{l}{\textbf{\textit{InternVL3.5-8B}}} \\
\rowcolor[gray]{0.95} 
\hspace{1em} + \method
& \textbf{41.5} & \textbf{40.6} 
& \textbf{41.8} & \textbf{41.5} & \textbf{41.7} \\
\hspace{1em} w/o Layer Probing
& 37.6 & 36.4
& 37.5 & 38.0 & 37.9 \\
\hspace{1em} w/o Textual Tagging
& 39.8 & 38.5 
& 39.4 & 40.0 & 39.8 \\
\hspace{1em} w/o Visual Zoom  
& 39.2 & 38.9 
& 40.5 & 39.0 & 39.6 \\

\bottomrule
\end{tabular}
\caption{Component ablation of \method on E-VQA and InfoSeek. For each
8B backbone, we remove one module at a time: proof-sensitive layer probing,
textual evidence tagging, or visual zoom. Bold
marks the best result within each backbone.}
\label{tab:ablation1}
\end{table}

\paragraph{Textual-side sensitivity.}
Figure~\ref{fig:visual_zoom_hparams}(a) first varies the retrieval breadth
\(K_{\mathrm{ret}}\), the number of retrieved passages concatenated before
sentence scoring and proof tagging. Accuracy improves from
\(K_{\mathrm{ret}}=1\) to \(5\), indicating that one passage often misses useful
evidence, but \(K_{\mathrm{ret}}=7\) gives no further gain and adds more
distractors. We therefore use \(K_{\mathrm{ret}}=5\) for all main-table and
baseline results. With this retrieval breadth fixed,
Figure~\ref{fig:visual_zoom_hparams}(b) varies the tagging threshold
\(\alpha\). Larger \(\alpha\) tags more sentences; the selected setting
\(\alpha=0.2\), chosen on \(\mathcal{D}_{\mathrm{diag}}\), retains sentences
within \(80\%\) of the top textual attention score. Both backbones peak at this
selective setting, while \(\alpha=0\) (no sentence tags) and \(\alpha=1\) (all
retrieved sentences tagged) lose about two to three Avg Acc. points, showing
that textual guidance works through selective proof marking.

\paragraph{Visual-zoom sensitivity.}
Figure~\ref{fig:visual_zoom_hparams}(c) and (d) vary the deformation strength
\(\lambda\) and magnification cap \(\rho\). The settings \(\lambda=0\) and
\(\rho=1\) both reduce to an identity grid, while moderate values improve
accuracy and overly strong deformation amplifies attention noise. We use
\(\lambda=0.3\) and \(\rho=2.0\), which caps each row or column at
\(2\times\) its uniform budget and each patch at \(4\times\) area
magnification. Figure~3 in
Appendix~E shows the joint sweep.

\subsection{\textbf{Ablations: Why Does \method Work?}}

Table~\ref{tab:ablation1} removes each component of \method in turn.

\noindent\textbf{Proof-sensitive layer probing.}
Replacing the selected layer sets with aggregation over all decoder layers causes
the largest drop. Avg decreases by 4.5 points for Qwen3-VL-8B and 4.0 points
for InternVL3.5-8B, where Avg is the mean of E-VQA All and InfoSeek All. This
result confirms that proof attention is depth-dependent and that selecting
layers with strong proof localization is essential.

\noindent\textbf{Textual evidence tagging.}
Removing textual tagging lowers Avg by 2.5 points on Qwen3-VL-8B and 2.0 on
InternVL3.5-8B (Table~\ref{tab:ablation1}). Additional textual ablations in
Appendix~F, with visual zoom fixed, isolate
selection from tag insertion.
Across both backbones, selective tagging improves Avg by roughly 2--3 points
over tagging all sentences, while tagging all and none are tied. Thus,
the gain comes from isolating likely proof, not uniformly marking more text.

\noindent\textbf{Visual zoom.}
Removing visual zoom lowers Avg by 2.4 and 1.9 points, respectively, showing that visual proof
magnification complements textual tagging. Additional visual ablations in
Appendix~F, with textual tagging fixed, compare our
zoom with crop-and-append and mask-based alternatives. Our zoom exceeds the
strongest alternative by about one Avg point on both backbones, with mask-based
methods trailing further. This result favors context-preserving resolution
reallocation over cropping or masking.

Together, these results show that depth-selective attention identifies useful
evidence and the two branches magnify it.
% Appendix~\ref{app:fine_detail_methods} compares
% recent fine-detail methods and clarifies the localization scope in
% Tables~\ref{tab:fine-detail-methods} and~\ref{tab:method-scope}.

\section{Conclusion}

KB-VQA remains difficult after relevant evidence is retrieved because
answer-bearing text and visual details may still be poorly exposed to the
model. We identify this proof-use bottleneck and find that frozen MLLMs
localize textual and visual proof at different decoder depths. Building on this
finding, \method is a training-free framework that turns modality-specific
internal signals into multimodal proof magnification. Unlike retrieval-centered
work, it improves how existing evidence is presented while preserving its
context, addressing the underexplored interface between retrieval and
reasoning. Consistent gains on Encyclopedic-VQA and InfoSeek validate this
shift. We hope it motivates future systems to jointly optimize evidence
acquisition and presentation across richer multimodal sources.

{
  \small
  \bibliographystyle{ieeenat_fullname}
  \bibliography{compassion}
}

\end{document}